\documentclass[conference]{IEEEtran}
\IEEEoverridecommandlockouts
\usepackage[T1]{fontenc}
\usepackage{times}

\usepackage[numbers]{natbib}
\usepackage{multicol}
\usepackage[bookmarks=true]{hyperref}
\usepackage[table]{xcolor}
\usepackage{amsmath,amssymb}
\usepackage{booktabs}
\usepackage{array}
\usepackage{multirow}
\usepackage{graphicx}
\usepackage{algorithm}
\usepackage{algpseudocode}

\hypersetup{
   pdfauthor={Han Yu, Yubiao Ma},
   pdftitle={Taming First-Order Gradients in Differentiable World Models for Agile Humanoid Control},
   pdfsubject={Whole-Body Humanoid Control via Differentiable World Models},
   pdfkeywords={Whole-Body Humanoid Control; Differentiable World Models; First-Order Policy Optimization},
   colorlinks=true,
   linkcolor=blue!55!black,
   citecolor=blue!55!black,
   urlcolor=blue!55!black
}

\definecolor{rssgain}{HTML}{16794B}   % Muted forest green (improvement)
\definecolor{rssdrop}{HTML}{B91C1C}   % Muted brick crimson (degradation)
\definecolor{rssneu}{HTML}{64748B}    % Slate gray (negligible/neutral)
\definecolor{oursrow}{HTML}{EDF7F4}   % Subtle light mint tint for Ours row

\newcommand{\R}{\mathbb{R}}
\newcommand{\E}{\mathbb{E}}
\newcommand{\softplus}{\mathrm{softplus}}
\newcommand{\median}{\mathrm{median}}
\newcommand{\clip}{\mathrm{clip}}
\newcommand{\sg}{\mathrm{sg}}
\newcommand{\orig}{\textsc{SuperMimic}}
\newcommand{\ours}{Ours}
\newcommand{\gain}[1]{\textcolor{rssgain}{\textbf{#1}}}
\newcommand{\drop}[1]{\textcolor{rssdrop}{#1}}
\newcommand{\dropb}[1]{\textcolor{rssdrop}{\textbf{#1}}}
\newcommand{\neu}[1]{\textcolor{rssneu}{#1}}

\AtBeginDocument{%
  \setlength{\abovedisplayskip}{4.5pt plus 1.5pt minus 1pt}%
  \setlength{\belowdisplayskip}{4.5pt plus 1.5pt minus 1pt}%
  \setlength{\abovedisplayshortskip}{3pt plus 1pt minus 1pt}%
  \setlength{\belowdisplayshortskip}{3pt plus 1pt minus 1pt}%
}

\begin{document}

\title{Taming First-Order Gradients in Differentiable World Models for Agile Humanoid Control}

\author{Han Yu$^{1}$ and Yubiao Ma$^{2}$%
\thanks{$^{1}$Humanoid Robotics (Shanghai) Co., Ltd., Shanghai 201203, China.}%
\thanks{$^{2}$Beijing Institute of Technology, Beijing, China.}%
}

\maketitle

\begin{abstract}
Unlike model-free reinforcement learning, which relies on scalar returns, differentiable world-model control learns exclusively via first-order pathwise gradients through imagined dynamics. While systems such as \orig\ enable fast whole-body humanoid tracking, scaling to agile skills exposes three coupled sources of gradient distortion: pathwise rollout gradients truncated by short horizons and corrupted by contact spikes; terminal value derivatives left unconstrained by scalar regression, confounded across survival and tracking timescales, and biased away from rigid-body physics; and gradient support misaligned with hard transitions and model errors. We present a unified gradient-fidelity algorithm addressing all three factors jointly via median-capped long-horizon backpropagation with cosine annealing, a factored survival--tracking critic grounded in real trajectories with single-pass Sobolev derivative alignment, and error-aware prioritized rollouts bootstrapped by a vanishing residual inverse-dynamics prior. Across three seeds on a 29-DoF Unitree G1 (440 motions), our method matches \orig's converged accuracy in 2.7$\times$ and 3.1$\times$ fewer GPU-hours under generalized and maximal coordinates without retuning, lowers final kinematic errors by 23--34\%, surpasses \orig's converged agile accuracy within 30\% of training updates, preserves 15--25\% lower errors under unseen friction, payload, and push perturbations, and is validated by 3-seed leave-one-out ablations.
\end{abstract}

\IEEEpeerreviewmaketitle

% ============================================================================
\section{Introduction}
\label{sec:intro}
% ============================================================================

Enabling humanoid robots to track hundreds of expressive and highly dynamic human behaviors---from rapid locomotion and high kicks to floor-to-air kip-ups and airborne flips---under physical domain randomization (DR) remains a central challenge in legged robotics~\cite{peng2018deepmimic,cheng2024exbody,he2024omnih2o,he2025asap,liao2025beyondmimic}. Model-free reinforcement learning (RL) has achieved impressive hardware transfer, yet scaling it across broad motion libraries demands billions of simulator steps or costly specialist distillation. Differentiable world-model backpropagation through time (WM-BPTT), pioneered by \citet{liao2026supermimic} (\orig), offers an appealing alternative: by fitting a neural dynamics model online from rigid-body simulator transitions and differentiating analytic rewards through imagined rollouts, a single GPU can learn a unified tracker in hours.

Despite this promise, baseline WM-BPTT hits a sharp accuracy ceiling on agile, high-impulse skills. Unlike model-free RL, which only requires accurate scalar return estimates, differentiable WM-BPTT updates the policy exclusively through \emph{first-order pathwise gradients}. Consequently, its performance is governed not by policy capacity, but by three coupled sources of gradient distortion: (i)~short imagined horizons truncate credit across takeoff, flight, and landing, whereas extending horizons or step sizes amplifies rare gradient spikes at stiff ground contacts; (ii)~fitting a monolithic scalar critic solely to imagined rollouts conflates tracking fidelity with long-horizon survival, leaves terminal state derivatives completely unconstrained even though policy updates depend solely on those derivatives, and allows model error to bias values away from real physics; and (iii)~uniform rollout starts and return-only resets misallocate gradient computation toward easy clips while neglecting high-error transitions.

In this paper, we argue that restoring \emph{first-order gradient fidelity} across all three factors unlocks differentiable world-model control. We hypothesize that (i)~jointly stabilizing pathwise rollouts, aligning and grounding terminal critic derivatives in real trajectories, and prioritizing rollout support lowers tracking errors across all kinematic dimensions while reducing wall-clock GPU-hours to \orig's converged accuracy by over $2\times$; (ii)~grounding critic and failure estimation in physical rollouts while decaying an early kinematic prior to zero yields stable standalone convergence under DR; and (iii)~because these remedies repair coordinate-agnostic WM-BPTT optimization geometry, the identical algorithm transfers without retuning between generalized (\texttt{GenCoord}) and maximal (\texttt{MaxCoord}) coordinates, with largest gains on agile skills.

Experiments on the 29-DoF Unitree G1 across 440 motions and 81 agile skills confirm all three hypotheses over three seeds against original \orig, delivering faster wall-clock convergence, uniformly lower kinematic errors and cross-seed variance, stronger robustness under unseen friction, payload, and push perturbations, and verified leave-one-out ablations.

\begin{figure*}[t]
  \centering
  \includegraphics[width=0.90\textwidth]{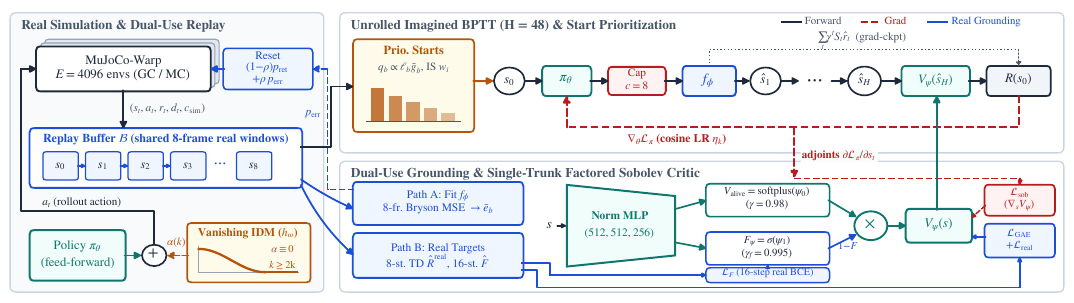}
  \caption{\textbf{Overview of our gradient-fidelity WM-BPTT training loop built upon \orig.} We repair all three factors of Eq.~\eqref{eq:grad_decomp}: stabilized $H{=}48$ pathwise rollouts (top right), a factored Sobolev critic grounded in real 8-frame windows via Path~B (bottom right), and aligned gradient support via Path~A error-aware resets, prioritized starts, and a vanishing early IDM prior (left). All auxiliary modules operate only during training.}
  \label{fig:arch}
\end{figure*}

% ============================================================================
\section{Related Work}
\label{sec:related}
% ============================================================================

Whole-body humanoid tracking has progressed rapidly from physics-based character animation~\cite{peng2018deepmimic,luo2023phc} to real-world humanoid controllers. Model-free systems such as ExBody~\cite{cheng2024exbody}, DWL~\cite{gu2024dwl}, OmniH2O~\cite{he2024omnih2o}, ASAP~\cite{he2025asap}, and BeyondMimic~\cite{liao2025beyondmimic} achieve impressive agility via tracking rewards, denoising world-model state estimation, delta-action dynamics alignment, or guided diffusion, but rely on high-variance model-free policy gradients that demand heavy simulation budgets across large libraries. Model-based policy optimization improves sample efficiency by differentiating through physics engines (SHAC~\cite{xu2022shac}) or learned forward models (ControlVAE~\cite{yao2022controlvae}, SVG~\cite{heess2015svg}, DreamerV3~\cite{hafner2025dreamerv3}, TD-MPC2~\cite{hansen2024tdmpc2}, \orig~\cite{liao2026supermimic}). Staying within \orig's feed-forward WM-BPTT paradigm---avoiding test-time planning~\cite{hansen2024tdmpc2}---we unite Sobolev derivative supervision~\cite{czarnecki2017sobolev}, generalized advantage estimation (GAE)~\cite{schulman2016gae}, prioritized sampling~\cite{schaul2016per}, and vanishing residual scaffolding~\cite{silver2018residual} to stabilize long-horizon BPTT gradients, align terminal critic derivatives, and ground imagined values directly in rigid-body physics.

% ============================================================================
\section{Preliminaries}
\label{sec:prelim}
% ============================================================================

We adopt the 29-DoF Unitree G1 formulation, reward, and soft termination of \citet{liao2026supermimic}. At each iteration, $E{=}4096$ parallel MuJoCo-Warp environments collect real transitions $(s_t, a_t, r_t, d_t, c_{\mathrm{sim}})$ into a cyclic buffer $\mathcal{B}$, where $c_{\mathrm{sim}}$ encodes per-environment physical parameters (foot friction, torso COM offset, encoder bias). A neural forward model $f_\phi(s_{\mathrm{rep}}, a_t, c_{\mathrm{sim}})$ predicts frame-local velocity increments integrated into $(\hat{s}_{t+1}, \hat{r}_t, \hat{p}_t)$, trained on 8-frame autoregressive real windows via Bryson-weighted MSE. We consider both native representations:
\begin{enumerate}
  \item \texttt{GenCoord}: generalized root and joint state $s_{\mathrm{rep}}{=}[z, g_b,\allowbreak v_b, \omega_b, q_j, \dot{q}_j]\in\R^{68}$, recovering poses via differentiable forward kinematics (FK).
  \item \texttt{MaxCoord}: per-body root-relative positions, 6D orientations, and twists plus root height and projected gravity $g_b$~\cite{yao2022controlvae}, recovering joint states via analytic inverse kinematics (AnalyticIK).
\end{enumerate}
With $f_\phi$ fixed, $\pi_\theta$ maximizes survival-masked $H$-step imagined returns ($S_0{=}1$, $S_{t+1}{=}S_t(1{-}\hat{p}_t)$),
\begin{equation}
  R(s_0) = \sum_{t=0}^{H-1} \gamma^t S_t \hat{r}_t + \gamma^H S_H V_\psi(\hat{s}_H),
  \label{eq:bptt}
\end{equation}
by minimizing $\mathcal{L}_\pi(\theta){=}\E_{s_0\sim q}[w(s_0)(-R(s_0){+}\mathcal{L}_{\mathrm{aux}})]$.

% ============================================================================
\section{Method}
\label{sec:method}
% ============================================================================

Differentiating Eq.~\eqref{eq:bptt} exposes the three coupled factors governing every first-order WM-BPTT policy update:
\begin{align}
  \nabla_\theta \mathcal{L}_\pi &= -\E_{\underbrace{\scriptstyle s_0\sim q}_{\text{\S\ref{sec:method_support}}}}\!\Big[ w(s_0)\,\Big(
  \underbrace{\nabla_\theta \textstyle\sum_{t=0}^{H-1} \gamma^t S_t \hat{r}_t}_{\text{Pathwise Rollout (\S\ref{sec:method_bptt})}} \nonumber\\
  &\quad + \gamma^H S_H \underbrace{\nabla_{\hat{s}_H} V_\psi}_{\text{Jacobian (\S\ref{sec:method_critic})}}\!\nabla_\theta \hat{s}_H \Big) \Big] + \nabla_\theta \mathcal{L}_{\mathrm{aux}}.
  \label{eq:grad_decomp}
\end{align}
Baseline \orig\ suffers distortion in all three factors; we restore first-order gradient fidelity jointly inside one unified training loop (Fig.~\ref{fig:arch}, Algorithm~\ref{alg:ours}).

\subsection{Stabilizing Pathwise Rollout Gradients}
\label{sec:method_bptt}

\begin{figure*}[t]
  \centering
  \includegraphics[width=0.94\textwidth]{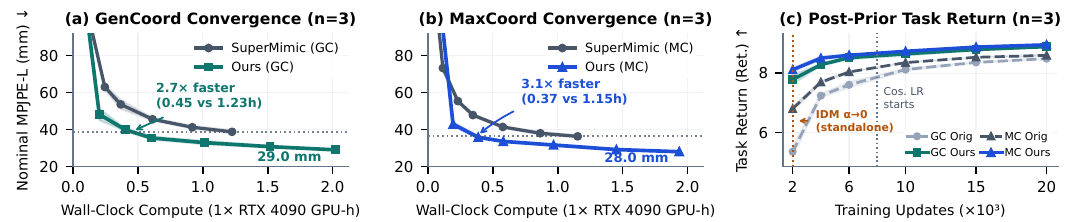}
  \caption{\textbf{Wall-clock efficiency and standalone post-prior return ($n{=}3$, 1$\times$ RTX~4090).} \ours\ matches converged \orig\ 2.7$\times$ faster on (a)~\texttt{GenCoord} (0.45 vs.\ 1.23\,h) and 3.1$\times$ faster on (b)~\texttt{MaxCoord} (0.37 vs.\ 1.15\,h); (c)~composite task return (Ret.) rises monotonically after prior handover ($\alpha{\equiv}0$).}
  \label{fig:curves}
\end{figure*}

High-impulse skills such as flips and kip-ups require anticipating landing dynamics well past 32 steps. We extend imagined rollouts to $H{=}48$ via non-reentrant actor activation checkpointing (omitting RNG-state saving for CUDA-graph compatibility). Because discontinuous ground contacts trigger rare backward spikes on a few parallel trajectories, a custom autograd operator acts as identity forward and caps each trajectory's action gradient $g_{t,i}{=}\partial\mathcal{L}_\pi/\partial a_{t,i}$ at $c{=}8.0$ times the batch median norm:
\begin{align}
  \kappa_t &= c \cdot \median_j \|g_{t,j}\|_2, \nonumber\\
  \tilde{g}_{t,i} &= \min\!\left(1,\, \frac{\kappa_t}{\|g_{t,i}\|_2 + \epsilon}\right) g_{t,i}.
  \label{eq:cap}
\end{align}
Unlike global clipping, Eq.~\eqref{eq:cap} suppresses contact outliers without shrinking nominal gradients. Bounding the tail enables a larger initial rate $\eta_0{=}4{\times}10^{-4}$ for fast early learning, followed by in-place cosine annealing over $[k_s,k_e]{=}[8\mathrm{k},20\mathrm{k}]$ to $\eta_{\min}{=}10^{-4}$ across Muon~\cite{jordan2024muon} (hidden linear weights) and fused Adam:
\begin{equation}
  \eta_k = \eta_{\min} + \tfrac{1}{2}(\eta_0 - \eta_{\min})\!\left(1 + \cos\frac{\pi (k - k_s)}{k_e - k_s}\right).
  \label{eq:cos}
\end{equation}

\subsection{Derivative-Aligned, Sim-Grounded Critic}
\label{sec:method_critic}

In Eq.~\eqref{eq:grad_decomp}, the critic enters policy updates solely via $\nabla_{\hat{s}_H}V_\psi$, which we decouple, align, and ground in real physics:

\textbf{Factored survival--tracking value.} Accurate kinematic tracking favors a shorter reward discount ($\gamma{=}0.98$), whereas fall avoidance requires a longer horizon ($\gamma_f{=}0.995$). We replace \orig's scalar critic with an empirically normalized $(512,512,256)$ MLP branching into alive-return and failure-probability heads $(\psi_0,\psi_1)$:
\begin{align}
  V_\psi(s) &= \big(1 - F_\psi(s)\big)\,V_{\mathrm{alive},\psi}(s), \nonumber\\
  V_{\mathrm{alive},\psi}(s) &= \softplus(\psi_0(s)), \qquad
  F_\psi(s) = \sigma(\psi_1(s)).
  \label{eq:factored}
\end{align}
The failure head trains on 16-step real windows from recent 192-step history (masking truncations) via binary cross-entropy ($w_f{=}0.5$),
\begin{align}
  \mathcal{L}_F &= w_f\,\mathrm{BCE}\big(\psi_1(z_0),\,\hat{F}_0\big), \nonumber\\
  \hat{F}_j &= d_j + (1{-}d_j)\gamma_f\hat{F}_{j+1},
  \label{eq:fail}
\end{align}
bootstrapped from an EMA target critic $\bar\psi$ ($\tau{=}0.05$, synced normalizer). By the product rule,
\begin{equation}
  \nabla_s V_\psi = (1{-}F_\psi)\nabla_s V_{\mathrm{alive}} - V_{\mathrm{alive}}\nabla_s F_\psi,
  \label{eq:prodrule}
\end{equation}
so rising fall risk automatically injects a reward-scaled stabilizing gradient into BPTT. Imagined GAE($\lambda{=}0.95$)~\cite{schulman2016gae} targets fit over 4 epochs from a 4-slot FIFO replay.

\textbf{Single-pass BPTT Sobolev alignment.} Because scalar value MSE leaves $\nabla_{s_{\mathrm{rep}}}V_\psi$ unconstrained, we harvest intermediate state adjoints $\{\partial\mathcal{L}_\pi/\partial s_t\}_{t=1}^{H-1}$ during the policy's single backward pass and apply a survival-masked Sobolev loss ($S_{\min}{=}0.1$, $w_{\mathrm{sob}}{=}0.03$, state std $\sigma_s$) on one minibatch per critic epoch (cap 16{,}384):
\begin{align}
  g_{t,i}^{\mathrm{tgt}} &= \sg\!\left(-\frac{B}{\gamma^t S_{t,i} w_i}\frac{\partial \mathcal{L}_\pi}{\partial s_{t,i}}\right), \nonumber\\
  \mathcal{L}_{\mathrm{sob}} &= w_{\mathrm{sob}}\,\E_{S\ge 0.1}\!\left\|\sigma_s \odot (\nabla_{s_{\mathrm{rep}}}V_\psi - g^{\mathrm{tgt}})\right\|_2^2.
  \label{eq:sobolev}
\end{align}

\textbf{Dual-use real-value TD grounding.} Reusing the 8-frame real windows already sampled for $f_\phi$ at zero extra simulator steps, we compute physical TD targets over non-truncated $L_v{=}8$-step windows from recent 96-step buffer history using real rewards $r_j$ and EMA bootstrap $V_{\bar\psi}(z_{L_v})$,
\begin{align}
  \hat{R}_0^{\mathrm{real}} &= \sum_{j=0}^{L_v-1} \gamma^j \!\left(\prod_{m<j}(1{-}d_m)\right)\! r_j \nonumber\\
  &\quad + \gamma^{L_v}\!\left(\prod_{m<L_v}(1{-}d_m)\right)\! V_{\bar\psi}(z_{L_v}), \nonumber\\
  \mathcal{L}_{\mathrm{real}} &= w_{\mathrm{rv}}\,\E\big[(V_\psi(z_0)-\hat{R}_0^{\mathrm{real}})^2\big],
  \label{eq:realv}
\end{align}
with $w_{\mathrm{rv}}{=}0.5$ per critic minibatch to ground values.

\subsection{Aligning Gradient Support and Early Rollouts}
\label{sec:method_support}

Even accurate gradients waste compute on easy clips or model errors; we align rollout support along three axes:

\textbf{Error-aware resets.} Per-trajectory 8-frame Bryson world-model errors $e(\tau)$ maintain a per-bin EMA $\bar{e}_b$ blended into return-based resets $p_{\mathrm{ret}}$ ($\rho{=}0.2$):
\begin{align}
  p_{\mathrm{err}}(b) &\propto \clip\!\left(\frac{\bar{e}_b}{\median_{b'}\bar{e}_{b'}},\, 0.2,\, 5.0\right), \nonumber\\
  p_{\mathrm{reset}} &= (1{-}\rho)\,p_{\mathrm{ret}} + \rho\,p_{\mathrm{err}}.
  \label{eq:wmreset}
\end{align}

\begin{table*}[t]
\centering
\caption{Three-seed ($n{=}3$) kinematic comparison of \ours\ vs.\ \orig\ across representations, reporting \orig\ (Orig), \ours, and relative error reduction ($\Delta$) at Early (30\% updates), Final (converged), and zero-shot physical perturbations.}
\label{tab:main}
\footnotesize
\setlength{\tabcolsep}{3.3pt}
\renewcommand{\arraystretch}{0.80}
\resizebox{\textwidth}{!}{%
\begin{tabular}{@{}ll rrr rrr rrr rrr@{}}
\toprule
& & \multicolumn{3}{c}{\textbf{MPJPE-L (mm) $\downarrow$}} & \multicolumn{3}{c}{\textbf{EE Pos (mm) $\downarrow$}} & \multicolumn{3}{c}{\textbf{Body Rot (rad) $\downarrow$}} & \multicolumn{3}{c}{\textbf{Joint Pos (rad) $\downarrow$}} \\
\cmidrule(lr){3-5}\cmidrule(lr){6-8}\cmidrule(lr){9-11}\cmidrule(lr){12-14}
Rep. & Milestone / Regime & Orig & \textbf{Ours} & $\Delta$ & Orig & \textbf{Ours} & $\Delta$ & Orig & \textbf{Ours} & $\Delta$ & Orig & \textbf{Ours} & $\Delta$ \\
\midrule
\multirow{7}{*}{\texttt{GenCoord}}
  & Full Lib.\ (Early, 30\%) & 53.57 & \textbf{35.41} & \gain{$-$33.9\%} & 81.15 & \textbf{52.53} & \gain{$-$35.3\%} & 0.217 & \textbf{0.128} & \gain{$-$41.1\%} & 0.945 & \textbf{0.544} & \gain{$-$42.5\%} \\
  & 81 Agile (Early, 30\%)$^*$ & 78.65 & \textbf{49.10} & \gain{$-$37.6\%} & 125.88 & \textbf{78.47} & \gain{$-$37.7\%} & 0.333 & \textbf{0.197} & \gain{$-$40.8\%} & 1.346 & \textbf{0.814} & \gain{$-$39.5\%} \\
  \addlinespace[1.5pt]
  & Full Lib.\ (Final) & 38.76 & \textbf{29.00} & \gain{$-$25.2\%} & 57.25 & \textbf{42.40} & \gain{$-$25.9\%} & 0.142 & \textbf{0.099} & \gain{$-$30.3\%} & 0.635 & \textbf{0.421} & \gain{$-$33.8\%} \\
  & 81 Agile (Final) & 52.38 & \textbf{37.89} & \gain{$-$27.7\%} & 83.57 & \textbf{60.53} & \gain{$-$27.6\%} & 0.210 & \textbf{0.143} & \gain{$-$31.8\%} & 0.881 & \textbf{0.571} & \gain{$-$35.2\%} \\
  & Low Friction ($\mu{=}0.3$) & 44.41 & \textbf{33.78} & \gain{$-$23.9\%} & 65.85 & \textbf{49.27} & \gain{$-$25.2\%} & 0.159 & \textbf{0.112} & \gain{$-$29.4\%} & 0.680 & \textbf{0.460} & \gain{$-$32.4\%} \\
  & Payload ($\Delta m{=}{+}6\,\text{kg}$) & 47.43 & \textbf{36.85} & \gain{$-$22.3\%} & 66.78 & \textbf{50.53} & \gain{$-$24.3\%} & 0.163 & \textbf{0.120} & \gain{$-$26.7\%} & 0.691 & \textbf{0.478} & \gain{$-$30.9\%} \\
  & Push ($F{=}100\,\text{N}$) & 46.26 & \textbf{37.78} & \gain{$-$18.3\%} & 68.33 & \textbf{55.45} & \gain{$-$18.8\%} & 0.166 & \textbf{0.127} & \gain{$-$23.8\%} & 0.706 & \textbf{0.514} & \gain{$-$27.2\%} \\
\midrule
\multirow{7}{*}{\texttt{MaxCoord}}
  & Full Lib.\ (Early, 30\%) & 47.81 & \textbf{33.57} & \gain{$-$29.8\%} & 72.97 & \textbf{50.54} & \gain{$-$30.7\%} & 0.187 & \textbf{0.118} & \gain{$-$36.7\%} & 0.799 & \textbf{0.492} & \gain{$-$38.4\%} \\
  & 81 Agile (Early, 30\%)$^*$ & 70.70 & \textbf{45.38} & \gain{$-$35.8\%} & 114.27 & \textbf{72.86} & \gain{$-$36.2\%} & 0.305 & \textbf{0.179} & \gain{$-$41.2\%} & 1.249 & \textbf{0.737} & \gain{$-$41.0\%} \\
  \addlinespace[1.5pt]
  & Full Lib.\ (Final) & 36.29 & \textbf{28.00} & \gain{$-$22.8\%} & 54.61 & \textbf{41.13} & \gain{$-$24.7\%} & 0.131 & \textbf{0.091} & \gain{$-$30.4\%} & 0.557 & \textbf{0.373} & \gain{$-$33.1\%} \\
  & 81 Agile (Final) & 50.07 & \textbf{35.73} & \gain{$-$28.6\%} & 80.15 & \textbf{56.90} & \gain{$-$29.0\%} & 0.203 & \textbf{0.132} & \gain{$-$35.1\%} & 0.839 & \textbf{0.523} & \gain{$-$37.7\%} \\
  & Low Friction ($\mu{=}0.3$) & 41.62 & \textbf{32.89} & \gain{$-$21.0\%} & 62.50 & \textbf{48.12} & \gain{$-$23.0\%} & 0.145 & \textbf{0.104} & \gain{$-$28.1\%} & 0.600 & \textbf{0.421} & \gain{$-$29.9\%} \\
  & Payload ($\Delta m{=}{+}6\,\text{kg}$) & 45.91 & \textbf{36.93} & \gain{$-$19.6\%} & 64.97 & \textbf{50.24} & \gain{$-$22.7\%} & 0.153 & \textbf{0.112} & \gain{$-$26.7\%} & 0.622 & \textbf{0.440} & \gain{$-$29.2\%} \\
  & Push ($F{=}100\,\text{N}$) & 44.82 & \textbf{37.32} & \gain{$-$16.7\%} & 66.68 & \textbf{55.10} & \gain{$-$17.4\%} & 0.155 & \textbf{0.120} & \gain{$-$22.5\%} & 0.643 & \textbf{0.480} & \gain{$-$25.4\%} \\
\bottomrule
\end{tabular}}
\vspace{1pt}
\parbox{\textwidth}{\scriptsize 3-seed means ($n{=}3$); final nominal std: $\pm 0.14$ vs.\ $\pm 0.85$\,mm (GC), $\pm 0.07$ vs.\ $\pm 0.55$\,mm (MC); GPU-h (Early/Final): 0.61/2.02 vs.\ 0.37/1.23 (GC), 0.58/1.94 vs.\ 0.35/1.15 (MC). $^*$At 30\% updates, \ours\ surpasses converged \orig\ on 81 agile skills and lowers early agile falls by 52.7\% / 27.5\%.}
\end{table*}

\begin{figure*}[t]
  \centering
  \includegraphics[width=0.99\textwidth]{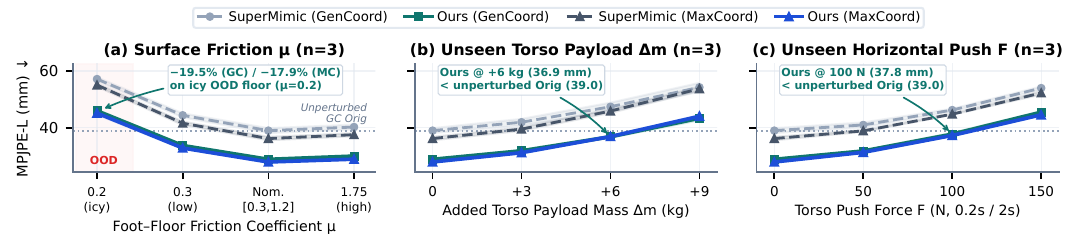}
  \caption{\textbf{Zero-shot physical perturbation robustness ($n{=}3$, converged, 440 motions).} Across (a)~surface friction $\mu$, (b)~unseen torso payloads $\Delta m$, and (c)~unseen horizontal pushes $F$, \ours\ retains 15--25\% lower MPJPE-L, outperforming unperturbed \orig\ (dotted) even at $+6\,\text{kg}$ or $100\,\text{N}$.}
  \label{fig:robust}
\end{figure*}

\textbf{Prioritized imagined starts.} We partition a $4B$ candidate pool into $K{=}32$ critic-value quantiles weighted by $\ell_b{=}1.5{-}b/31$ and median-normalized EMA rollout gradient norm $\tilde{g}_b$ (Eq.~\eqref{eq:cap}, clipped to $[\tfrac{1}{6},6]$), sampling $B$ starts without replacement after 100 warmup steps ($u{=}0.25$, $\beta{=}0.5$):
\begin{align}
  q_b &= \clip\!\left((1{-}u)\,\frac{\ell_b\tilde{g}_b}{\mathrm{mean}(\ell\tilde{g})} + u,\, \tfrac{1}{6},\, 6\right), \nonumber\\
  w_i &= \frac{q_{b(s_i)}^{-\beta}}{\mathrm{mean}_j(q_{b(s_j)}^{-\beta})}.
  \label{eq:prio}
\end{align}

\begin{algorithm}[b]
\caption{Gradient-Fidelity WM-BPTT}
\label{alg:ours}
\scriptsize
\begin{algorithmic}[1]
\Require \raggedright $H{=}48$, $c{=}8$, $(\gamma,\gamma_f){=}(0.98,0.995)$, $(w_f,w_{\mathrm{sob}},w_{\mathrm{rv}}){=}(0.5,0.03,0.5)$, $\rho{=}0.2$, $\beta{=}0.5$, schedules $\eta_k,\alpha(k)$
\Ensure \raggedright Trained policy $\pi_\theta$
\State Init $f_\phi$, $\pi_\theta$, factored critic $V_\psi$ with EMA $\bar\psi$, zero-init IDM $h_\omega$
\For{$k = 0, \dots, K{-}1$}
  \State Collect real MuJoCo rollouts via Eq.~\eqref{eq:idm} + noise; append to $\mathcal{B}$
  \State \textit{Path A:} Fit $f_\phi$ on 8-frame windows; update $\bar{e}_b$, $p_{\mathrm{reset}}$ (Eq.~\eqref{eq:wmreset})
  \State \textit{Path B:} Refresh 16-step $\hat{F}$ and 8-step $\hat{R}^{\mathrm{real}}$ (Eqs.~\eqref{eq:fail}, \eqref{eq:realv})
  \State Sample prioritized starts with IS weights $w$ via Eq.~\eqref{eq:prio}
  \State Unroll $f_\phi$ ($H{=}48$); apply cap Eq.~\eqref{eq:cap} in one backward pass for $\nabla_\theta\mathcal{L}_\pi$, adjoints $\{\partial\mathcal{L}_\pi/\partial s_t\}$, $\bar{g}_b$; step $\pi_\theta$ at $\eta_k$ (Eq.~\eqref{eq:cos})
  \State Fit $V_\psi$ on 4-slot FIFO GAE + $\mathcal{L}_F$ + $\mathcal{L}_{\mathrm{real}}$ + $\mathcal{L}_{\mathrm{sob}}$; update $\bar\psi$
  \If{$\alpha(k){>}0$} Fit $h_\omega$ on recent 1-step real transitions \EndIf
\EndFor
\end{algorithmic}
\end{algorithm}

\textbf{Vanishing residual IDM prior.} To stabilize early rollouts under error-aware resets, actions for $k{<}2000$ add a detached kinematic-plus-residual prior scaled by $\alpha(k)$:
\begin{align}
  a_t &= \pi_\theta(o_t) + \alpha(k)\,\sg\!\Big[a_{\mathrm{ref}}^{\mathrm{cl}}(q_t, q^{\mathrm{ref}}_{t+1}) \nonumber\\
  &\qquad\qquad + h_\omega(g_{b,t}, q_t, \dot{q}_t, q^{\mathrm{tgt}}_{t+1}, \dot{q}^{\mathrm{ref}}_{t+1}, c_{\mathrm{sim}})\Big], \nonumber\\
  q^{\mathrm{tgt}}_{t+1} &= q_t + \clip(q^{\mathrm{ref}}_{t+1}{-}q_t,\pm 0.35), \nonumber\\
  \alpha(k) &= \tfrac{1}{2}\!\left(1 + \cos\frac{\pi k}{2000}\right)\mathbf{1}_{k<2000},
  \label{eq:idm}
\end{align}
where $(g_{b,t}, q_t, \dot{q}_t)$ use state-agnostic extractors (slices on \texttt{GenCoord}, AnalyticIK on \texttt{MaxCoord}), and $h_\omega$ is a zero-init normalized $(512,256)$ MLP fitted to 1-step real transitions (LR $10^{-3}$, window $192$, clip $\pm 2.0$), stabilizing contacts until $\alpha{\equiv}0$ ($k{\ge}2000$) when $\pi_\theta$ runs standalone without auxiliary modules (Alg.~\ref{alg:ours}).

% ============================================================================
\section{Experiments}
\label{sec:exp}
% ============================================================================

\subsection{Experimental Protocol and Metrics}
\label{sec:exp_setup}
We compare \ours\ against original \orig\ on the 29-DoF Unitree G1 ($33.3\,\text{kg}$, $E{=}4096$ MuJoCo-Warp environments, 1$\times$ RTX~4090) across 440 motions and an 81-clip agile subset using \orig's exact actor, world model, reward, and simulator. All runs execute $K{=}20{,}000$ updates (equal simulator steps per update), evaluated at an \emph{early} milestone (30\% updates, $k{=}6{,}000$) and at \emph{convergence} ($k{=}20{,}000$), with GPU-hours tracked separately. Each entry averages three seeds ($n{=}3$) over $4.096\text{M}$-step deterministic rollouts on five metrics: \emph{MPJPE-L} (mm, root-relative link position error), \emph{EE Pos} (mm, hands/feet position error), \emph{Body Rot} (rad, link geodesic orientation error), \emph{Joint Pos} (rad, 29-DoF joint-angle error), and \emph{Ret.} ($\bar{r}{\times}100\,\uparrow$, mean per-step composite \orig\ tracking--survival reward). Because under-tracking can artificially lower resets, raw \emph{falls/1k} (early terminations per 1,000 steps) is cited only alongside tracking error (converged nominal survival exceeds 99.996\%/step for both methods), while Fig.~\ref{fig:curves}c and Table~\ref{tab:ablation} report \emph{Ret.} directly. Beyond training DR ($\mu{\in}[0.3,1.2]$, COM offset, encoder bias), zero-shot stress tests span friction $\mu{\in}\{0.2\text{ (icy OOD)}, 0.3, 1.75\}$, unseen torso payloads $\Delta m{\in}\{+3,+6,+9\}\,\text{kg}$, and unseen pushes $F{\in}\{50,100,150\}\,\text{N}$ ($0.2\,\text{s}$ every $2.0\,\text{s}$, random azimuths).

\begin{figure*}[t]
  \centering
  \includegraphics[width=0.94\textwidth]{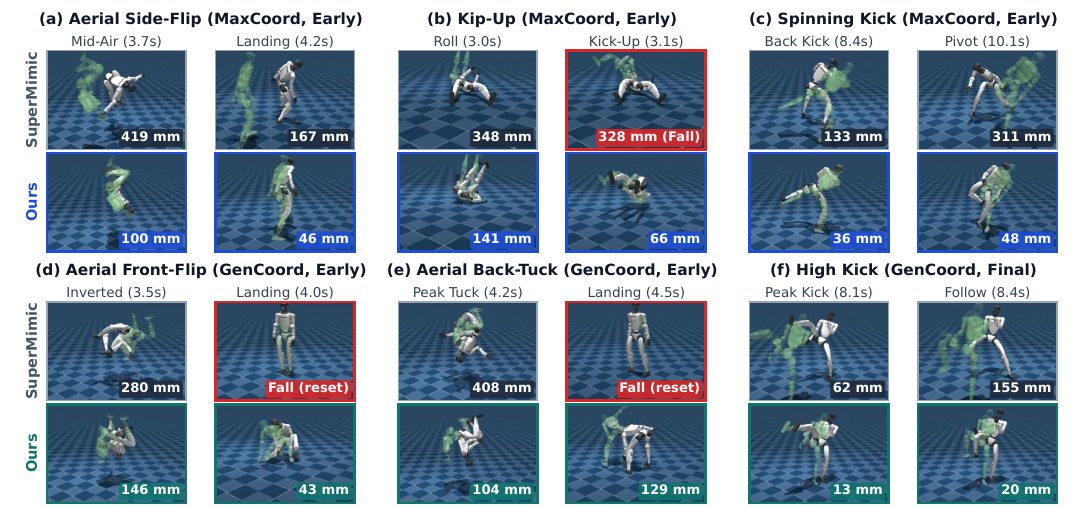}
  \caption{\textbf{Qualitative comparison across six agile skills on \texttt{MaxCoord} (top) and \texttt{GenCoord} (bottom); green ghost denotes reference.} Relative to \orig, \ours\ achieves clean mid-air inversion, kicking, and landing recovery on (a)~early aerial side-flips, (b)~early floor-to-air kip-ups where \orig\ collapses, (c)~early spinning kick combos, (d)~early aerial front-flips and (e)~back-tucks where \orig\ falls and resets, and (f)~converged single-leg high kicks.}
  \label{fig:qual}
\end{figure*}

\subsection{Convergence Efficiency and Representation Transfer}
\label{sec:exp_main}
Fig.~\ref{fig:curves} and Table~\ref{tab:main} evaluate wall-clock efficiency, cross-representation transfer, and standalone stability. Although $H{=}48$ rollouts and real-trajectory critic updates raise per-update cost by $1.65\times$, higher gradient fidelity reaches converged \orig\ accuracy 2.7$\times$ faster in GPU-hours on \texttt{GenCoord} and 3.1$\times$ faster on \texttt{MaxCoord} without retuning (Fig.~\ref{fig:curves}a--b), lowering MPJPE-L by 17.5\% and 15.5\% at equal GPU-hours. Inter-seed std at convergence contracts by 6.1--7.9$\times$, confirming repeatable optimization. Removing the IDM prior ($\alpha{\equiv}0$ at $k{=}2{,}000$, Fig.~\ref{fig:curves}c) causes no instability: \ours\ already leads \orig\ in \emph{Ret.} by $+$45.6\% (\texttt{GenCoord}) and $+$19.4\% (\texttt{MaxCoord}) at handover, rising monotonically to 8.90/8.96 vs.\ 8.49/8.60.

\subsection{High-Dynamic Agile Skills and Qualitative Behavior}
\label{sec:exp_agile}
Table~\ref{tab:main} shows larger relative gains on the 81 agile skills than on the full library, where contact spikes and short-horizon truncation are most acute. Within 30\% updates ($\approx$0.6\,GPU-h), \ours\ surpasses converged \orig\ on both representations while lowering early agile falls by 52.7\% and 27.5\%. Mid-training per-clip evaluation (50\% updates, \texttt{GenCoord}) confirms broad progress across 80 of 81 clips (median 42.8 vs.\ 57.4\,mm; p90 55.2 vs.\ 75.4\,mm). Fig.~\ref{fig:qual}a--f visualizes these gains directly: at 30\% updates \ours\ executes clean aerial inversions, kip-ups, and spinning kicks where \orig\ drifts or collapses into reset, and at convergence sharpens single-leg high-kick posture by over $3\times$.

\subsection{Zero-Shot Physical Perturbation Robustness}
\label{sec:exp_robust}
Fig.~\ref{fig:robust} sweeps all 10 zero-shot physical perturbation regimes ($n{=}3$). On unseen icy floors ($\mu{=}0.2$, Fig.~\ref{fig:robust}a), \ours\ retains 19.5\% (\texttt{GenCoord}) and 17.9\% (\texttt{MaxCoord}) lower MPJPE-L, while high-friction ($\mu{=}1.75$) gains match nominal (25.4\%/22.9\%). Across unseen payloads ($+3$ to $+9\,\text{kg}$) and pushes ($50$ to $150\,\text{N}$, Fig.~\ref{fig:robust}b--c), \ours\ preserves 15--24\% lower error, surpasses unperturbed \orig\ even at $+6\,\text{kg}$ or $100\,\text{N}$, and improves \emph{Ret.} by $+$3.3--7.3\% across all ten regimes. Under the harshest unseen $100$--$150\,\text{N}$ pushes and $\mu{=}0.2$ ice, tighter reference commitment incurs slightly more resets than under-tracking \orig, motivating payload and push DR in future work.

\subsection{Early-Stage Leave-One-Out Component Ablation}
\label{sec:exp_ablation}
Table~\ref{tab:ablation} isolates each component via 3-seed LOO ablations on \texttt{GenCoord} at 30\% updates (cosine LR begins at $k{=}8{,}000$, outside this early window). \ours\ attains the highest \emph{Ret.} across all eight variants on both full and agile suites, confirming complementarity across pillars: (A)~$H{=}48$ and median capping jointly stabilize pathwise credit; (B)~the factored critic yields the largest accuracy and return gain, Sobolev alignment tightens agile cross-seed std by $1.7\times$ ($\pm 2.45$ vs.\ $\pm 1.41$\,mm), and real-value TD averts a $+$22\% agile fall rise at matched error; and (C)~prioritized starts avert a $+$26\%/$+$27\% full/agile fall surge at matched MPJPE, while error-aware resets and the vanishing IDM prior jointly improve tracking and return.

\begin{table}[t]
\centering
\caption{Early 3-seed LOO ablation on \texttt{GenCoord} (30\% updates, $n{=}3$). A--C = \S\ref{sec:method_bptt}--\S\ref{sec:method_support}; \textcolor{rssgain}{\textbf{green}} = best, \textcolor{rssdrop}{red} = drop (\textcolor{rssdrop}{\textbf{bold}} = worst).}
\label{tab:ablation}
\scriptsize
\setlength{\tabcolsep}{2.7pt}
\renewcommand{\arraystretch}{0.86}
\begin{tabular}{@{}clcccc@{}}
\toprule
P. & Variant & Full (mm / $\Delta$) & Ret.\,$\uparrow$ & Agile (mm / $\Delta$) & Ret.\,$\uparrow$ \\
\midrule
\rowcolor{oursrow}
-- & \textbf{\ours\ (Full)} & \textbf{35.41} & \gain{8.53} & \textbf{49.10} & \gain{7.67} \\
\midrule
A & w/o $H{=}48$ ($H{=}32$) & 37.42 (\drop{+2.01}) & \drop{8.39} & 51.91 (\drop{+2.81}) & \drop{7.54} \\
A & w/o Median Cap & 37.13 (\drop{+1.72}) & \drop{8.44} & 51.55 (\drop{+2.46}) & \drop{7.57} \\
B & w/o Factored Critic & 40.66 (\dropb{+5.25}) & \dropb{8.36} & 53.83 (\dropb{+4.73}) & \dropb{7.51} \\
B & w/o BPTT Sobolev & 36.28 (\drop{+0.87}) & \drop{8.48} & 49.50 (\drop{+0.40}) & \drop{7.62} \\
B & w/o Real-Value TD & 34.96 (\neu{$-$0.45}) & \drop{8.51} & 48.72 (\neu{$-$0.38}) & \drop{7.66} \\
C & w/o Error Reset & 35.97 (\drop{+0.56}) & \drop{8.47} & 49.51 (\drop{+0.41}) & \drop{7.61} \\
C & w/o Prio.\ Starts & 35.40 (\neu{$-$0.01}) & \drop{8.51} & 48.60 (\neu{$-$0.50}) & \drop{7.66} \\
C & w/o Vanishing IDM & 37.04 (\drop{+1.63}) & \drop{8.45} & 52.46 (\drop{+3.36}) & \dropb{7.51} \\
\midrule
-- & \orig\ (Baseline) & 53.57 (\drop{+18.15}) & \drop{7.61} & 78.65 (\drop{+29.56}) & \drop{6.43} \\
\bottomrule
\end{tabular}
\end{table}

\newpage
% ============================================================================
\section{Limitations}
\label{sec:limitations}
% ============================================================================

Our current evaluation is conducted in simulation and incurs a $1.65\times$ higher per-update cost ($2.7$--$3.1\times$ net GPU-hour speedup). Extending ablations through full convergence, validating zero-shot transfer on physical Unitree G1 hardware with payload and push DR, and testing additional policy architectures and motion datasets remain important directions for future work.

% ============================================================================
\section{Conclusion}
\label{sec:conclusion}
% ============================================================================

Scaling WM-BPTT to agile humanoid control hinges on first-order gradient fidelity across pathwise rollouts, terminal critic Jacobians, and support allocation. Jointly repairing all three yields $2.7$--$3.1\times$ faster convergence, 23--34\% lower errors, 6--8$\times$ tighter variance, and strong zero-shot perturbation robustness across both representations without retuning.

\section*{Acknowledgment}

We thank Qiayuan Liao, the author of \orig~\cite{liao2026supermimic}, for his generous assistance in conducting comparative verification experiments.

\clearpage
\raggedbottom
\renewcommand{\bibfont}{\footnotesize}
\setlength{\bibsep}{3pt plus 1pt minus 0.5pt}
\bibliographystyle{plainnat}
\bibliography{references}

\end{document}